\documentclass[runningheads,a4paper]{llncs}
\newif\ifanonymous
\anonymousfalse   
\newif\iffinalcheck
\finalchecktrue  

\usepackage[T1]{fontenc}
\usepackage[utf8]{inputenc}
\usepackage{amsmath}
\usepackage{amsfonts}
\usepackage{newtxtext}
\usepackage[varvw]{newtxmath}
\usepackage{graphicx}
\usepackage{booktabs}
\usepackage{multirow}
\usepackage{makecell}
\usepackage{array}
\usepackage{cite}
\usepackage{url}

\usepackage{xcolor}

\ifanonymous
  \usepackage[pdftex,hidelinks,
    pdfauthor={},pdftitle={GPR-URBAN-VN: A Physics-Validated Dual-Frequency Benchmark for Subsurface Detection and Depth Estimation in Tropical Urban Pavements},
    pdfsubject={},pdfkeywords={},pdfcreator={},pdfproducer={}]{hyperref}
\else
  \usepackage[pdftex,hidelinks,
    pdfauthor={Dinh-Nguyen Tu and Hoang-Thien-Nga Nguyen and Hoai-Trung Dang},
    pdftitle={GPR-URBAN-VN: A Physics-Validated Dual-Frequency Benchmark for Subsurface Detection and Depth Estimation in Tropical Urban Pavements}]{hyperref}
\fi

\newcommand{\datasetname}{\textsc{GPR-Urban-VN}}

\newcommand{\etal}{\textit{et al.}\ }

\begin{document}

\title{\datasetname{}: A Physics-Validated Dual-Frequency Benchmark for Subsurface Detection and Depth Estimation in Tropical Urban Pavements}
\titlerunning{\datasetname{}: A Physics-Validated Dual-Frequency Benchmark}

\ifanonymous
  \author{Anonymous Author(s)}
  \authorrunning{Anonymous Author(s)}
  \institute{Affiliation withheld for review}
\else
  \author{Dinh-Nguyen Tu\inst{1}\orcidID{0009-0009-7489-1102}\thanks{Corresponding author.} \and
  Hoang-Thien-Nga Nguyen\inst{1}\orcidID{0009-0007-9383-7713} \and
  Hoai-Trung Dang\inst{2}\orcidID{0000-0002-8089-9380}}
  \authorrunning{D.-N. Tu et al.}
  \institute{High School for the Gifted, Vietnam National University Ho Chi Minh City, Ho Chi Minh City, Vietnam\\
  \email{tudinhbon2009@gmail.com} \and
  University of Science, Vietnam National University Ho Chi Minh City, Ho Chi Minh City, Vietnam}
\fi

\maketitle

\begin{abstract}
Ground penetrating radar (GPR) B-scans represent computational images of subsurface electromagnetic wavefields where buried utilities manifest as hyperbolic diffraction patterns. Developing learning-based interpretation for urban excavation safety requires open benchmarks combining instance-level annotations with verified physical geometry across variable moisture regimes. We introduce \datasetname{}, a physics-validated dual-frequency benchmark spanning 10,000 independent urban pavement scenarios (5,000 at 400~MHz and 5,000 at 700~MHz, unpaired) with 19,000 targets across seven classes. The dataset is structured in three tiers (scene metadata, float32 wavefield tensors, and $640\times640$ images) with 17,758 visible targets whose bounding boxes are analytically formulated and validated against FDTD background-subtraction scattered wavefields at a median pulse IoU of 0.76 (0.82 on cylindrical pipes). We establish a dual-task protocol evaluated on a leak-free geometry-disjoint split. For detection (Task 1), modern detectors achieve $\text{mAP}_{50}$ up to 0.893, revealing an asymmetric cross-frequency performance drop of 0.31--0.44 $\text{mAP}_{50}$. For depth estimation (Task 2), a visual regressor achieves a mean absolute error of 2.26~cm (versus 4.80~cm for analytical baselines), reducing error by 64.2\% in saturated subgrades (2.45~cm vs. 6.85~cm). While zero-shot sim-to-real transfer fails, joint training with scarce field labels (8--20 radargrams) yields a +0.29 $\text{mAP}_{50}$ gain over COCO pretraining, with genuine feature learning confirmed by a label-shuffled control ($p < 10^{-4}$). Splits, code, and preview data are publicly accessible.
\end{abstract}

\section{Introduction}\label{sec:intro}

Striking buried utilities during urban excavation causes severe service disruptions and safety hazards. Ground penetrating radar is the standard locating tool, yet interpretation remains largely manual and subjective~\cite{jaw2013locational}.

From a computer vision standpoint, a B-scan is a domain-specific computational image: its axes represent antenna position and two-way travel time, where a cylindrical target generates a hyperbola whose curvature encodes the effective wave velocity of the surrounding medium. Generic detectors can be adapted to such imagery~\cite{pham2018buried,lei2019automatic}, but benchmarking remains hindered because public GPR datasets either lack instance-level annotations with verified geometric ground truth (depth and radius), or cover only a single antenna frequency under narrow soil conditions (Sect.~\ref{sec:related}). Furthermore, field ground truth is costly, as verifying subterranean depth necessitates destructive trial trenching~\cite{terhuurne2024gpr}.

Simulation can supply exact geometry at scale, provided that wave propagation physics is rigorously modelled and benchmark protocols prevent geometric leakage across scenes. Synthetic data can also initialise detectors adapted in label-scarce regimes where field annotations are severely constrained; we evaluate this on two public field benchmarks. Furthermore, tropical urban environments present distinct physical challenges unaddressed by prior datasets: monsoon-driven subgrade moisture significantly alters dielectric permittivity and wave attenuation, modifying hyperbola curvature and restricting the depth horizon over which targets remain detectable.

This paper presents \datasetname{}, a physics-validated dual-frequency benchmark for subsurface utility detection and depth estimation beneath urban flexible pavements with moist tropical subgrades. Our contributions are:
\begin{enumerate}
  \item \textbf{A benchmark dataset.} 10,000 independent scenarios (5,000 at 400~MHz, 5,000 at 700~MHz) with 19,000 targets across seven classes with exact depth and radius, organised in three tiers: scene metadata, float32 wavefields, and $640\times640$ images with bounding boxes for the 17,758 visible targets with recorded echoes.
  \item \textbf{A validated generator and data quality audit.} A GPU FDTD solver verified against gprMax on canonical and pavement scenarios, a statistical audit of the Latin hypercube sampling, a geometric clearance audit, and validation of synthetic bounding boxes against full-wave FDTD references.
  \item \textbf{Reference baselines and stratified analysis.} A leak-free scenario split grouped by exact geometry, a dual-task benchmark protocol, two reference detectors (YOLO11-m and RT-DETR-l), an analytical and a learned depth baseline with tolerance-based metrics, and stratified evaluations across class, frequency, depth, and moisture.
  \item \textbf{Transferability and boundary analyses.} Extensive fine-tuning and joint training on two public field benchmarks (utilities and rebar) demonstrate that simulated pre-training decisively accelerates adaptation in label-scarce regimes, confirmed against label-shuffled controls. Systematic held-out experiments (frequency, moisture, depth), data-scaling curves, and perturbation stress tests delineate where numerical simulation reaches its limits.
\end{enumerate}

\section{Related Work}\label{sec:related}

\paragraph{GPR Datasets.} Recent public GPR datasets (Table~\ref{tab:dataset_comparison}) encompass field surveys of Dutch utility networks with trench-verified ground truth~\cite{terhuurne2024gpr}, annotated utility and void radargrams~\cite{mojahid2025utilities}, multi-view infrastructure damage collections~\cite{liu2025tigpr}, and road surveys annotated with coarse markers rather than instance bounding boxes~\cite{zhou2018automatic}.

\paragraph{Simulation and Pre-Training.} Closest in scope to our work is the bridge-deck benchmark of Hu~\cite{hu2025open}, which pairs 2,255 field rebar radargrams with 20,000 gprMax scans and reports that simulated pre-training improves detection. Synthetic data have also been explored for road anomaly inspection~\cite{zhou2022improving}, while Kang \etal~\cite{kang2026shape} show that zero-shot transfer collapses under domain shift, whereas synthetic pre-training followed by field fine-tuning yields substantial gains. Crucially, none of these collections simultaneously provides instance-level bounding boxes alongside exact physical depth and radius, dual-frequency acquisition, and controlled variation of subgrade moisture.

\begin{table}[t]
\centering
\caption{Comparison with recent public GPR datasets, from the specification and methods sections of each paper. ``---'': not reported in the paper. Moisture: ``Varied'' means soil moisture is a designed variable, ``Recorded'' that it is measured but not varied.}
\label{tab:dataset_comparison}
\scriptsize
\setlength{\tabcolsep}{1.6pt}
\begin{tabular}{@{}llcrlll@{}}
\toprule
Dataset & Source, setting & Freq. (MHz) & B-scans & Boxes & Depth/size GT & Moisture \\
\midrule
ter Huurne \etal 2024~\cite{terhuurne2024gpr} & Field, utilities (NL) & 500 & 959 & No & Trench & Recorded \\
Mojahid \etal 2025~\cite{mojahid2025utilities} & Field, utilities, voids & 200, 400 & 2,239 (aug.) & Yes & --- & --- \\
TIGPR 2025~\cite{liu2025tigpr} & Field, road/bridge damage & 3 systems & --- & Class & Cores, excav. & --- \\
Hu 2025~\cite{hu2025open} & Field + sim., rebar & 1200--2600 & 2,255 + 20,000 & Yes & --- & --- \\
Elseicy \& Solla 2025~\cite{elseicy2025rebar} & Field, rebar & --- & 2,528 & Yes & --- & --- \\
\midrule
\textbf{\datasetname{} (ours)} & Sim., urban pavement & 400/700 & 10,000 & Yes (17,758) & Exact & Varied \\
\bottomrule
\end{tabular}
\end{table}

\paragraph{Simulating GPR.} Finite-difference time-domain (FDTD) methods~\cite{yee1966numerical,taflove2005computational} represent the standard forward model, with gprMax~\cite{warren2016gprmax} serving as the open reference implementation. Realistic subsurface simulation requires incorporating dispersive soil dielectrics~\cite{peplinski1995dielectric} and antenna radiation patterns~\cite{giannakis2019realistic}. While gprMax is widely adopted, scaling to tens of thousands of complex scenarios benefits from specialized GPU implementations that maintain numerical fidelity.

\paragraph{Detection and Inversion on Radargrams.} Classical interpretation pipelines detect hyperbola apices and fit analytical curves to estimate propagation velocity, burial depth, and pipe radius~\cite{lei2019automatic}. Modern learning-based approaches, including convolutional and vision transformer detectors~\cite{pham2018buried,zhao2024rtdetr}, have shown strong promise for B-scan pattern recognition, and several works directly regress utility depth or diameter~\cite{stifanic2025automated}. However, existing studies predominantly evaluate on private, proprietary field surveys or ad-hoc synthetic collections, hindering standardized comparisons.

\section{The \datasetname{} Dataset}\label{sec:dataset}

\subsection{Data Architecture and Scene Specification}\label{sec:dataset_arch}
\begin{figure}[t]
  \centering
  \includegraphics[width=\textwidth]{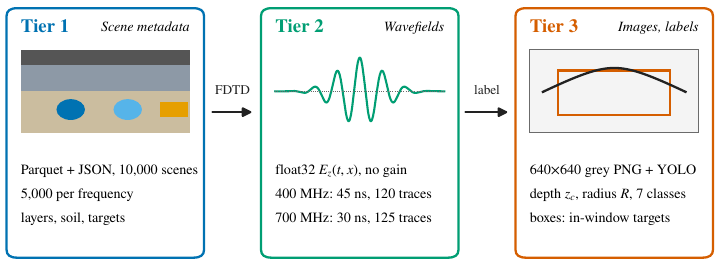}
  \Description{Block diagram of the three data tiers of the dataset: scene metadata (Tier 1), full-precision wavefields (Tier 2) and images with bounding boxes, depth and radius (Tier 3), and how each tier is derived from the previous one.}
  \caption{Organisation of \datasetname{}: Tier~1 scene metadata, Tier~2 full-precision wavefields, and Tier~3 images with bounding boxes, depth and radius}
  \label{fig:architecture}
\end{figure}

\datasetname{} comprises 10,000 scenarios encompassing 19,000 buried targets. Each scenario models a 2D cross-section of an urban road with one to three targets, simulated at a single frequency: 5,000 at 400~MHz and 5,000 at 700~MHz. Frequencies are assigned per scenario, so the two subsets are independent draws from a common design, not paired views of identical scenes. The data are organised in three tiers (Fig.~\ref{fig:architecture}):
\begin{itemize}
  \item \textbf{Tier 1, metadata:} layer thicknesses, permittivities, conductivities; target class, lateral position $x_c$, centre depth $z_c$, radius $R$ (or culvert dimensions), fill level, and crown depth $z_{\mathrm{top}}=z_c-R$ (culvert: $z_{\mathrm{top}}=z_c-h/2$ for outer height $h$).
  \item \textbf{Tier 2, wavefields:} received electric field $E_z(t,x)$ stored as unclipped float32 arrays, supporting full-waveform inversion and custom preprocessing.
  \item \textbf{Tier 3, images and labels:} $640\times640$ 8-bit radargrams with standard YOLO bounding boxes for the 17,758 targets with recorded echoes, accompanied by exact physical target depths ($z_c, z_{\mathrm{top}}$) and dimensions in the dataset tables.
\end{itemize}

\begin{figure}[t]
  \centering
  \includegraphics[width=0.72\textwidth]{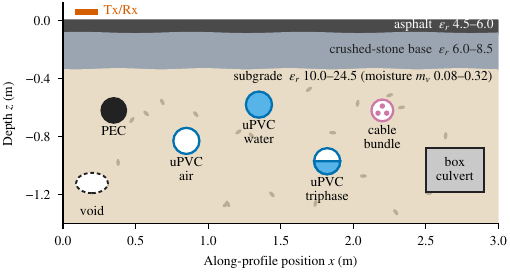}
  \Description{Schematic cross-section of an urban road with an asphalt layer, a crushed-stone base and a subgrade, rough interfaces and gravel clutter, containing one example of each of the seven buried target classes at different depths, with the antenna above the surface.}
  \caption{Scene model: cross-section with the three layers, rough interfaces, gravel clutter and one example of each of the seven target classes (schematic, not to scale; the three-phase uPVC pipe shows an intermediate fill level)}
  \label{fig:scene_model}
\end{figure}

\paragraph{Pavement and Subgrade.} Each scenario models a three-layer pavement stratigraphy (Fig.~\ref{fig:scene_model}): an asphalt surface course ($h_{\mathrm{asph}}\in[0.06,0.12]$~m, $\varepsilon_{r,\mathrm{asph}}\in[4.5,6.0]$, $\sigma_{\mathrm{asph}}\in[0.5,2.0]$~mS/m), a crushed-stone base ($h_{\mathrm{base}}\in[0.18,0.32]$~m, $\varepsilon_{r,\mathrm{base}}\in[6.0,8.5]$, $\sigma_{\mathrm{base}}\in[2.0,8.0]$~mS/m), and the subgrade. Parameter ranges reflect standard designs for flexible urban pavements in tropical environments. The subgrade permittivity follows the Peplinski model~\cite{peplinski1995dielectric} over volumetric moisture $m_v\in[0.08,0.32]$ (bulk density $1.60$~g/cm$^3$, sand fraction $0.40$, clay fraction $0.25$), giving $\varepsilon_{r,\mathrm{sub}}\in[10.0,24.5]$; the conductivity $\sigma_{\mathrm{sub}}\in[15,85]$~mS/m is sampled independently to represent varying salinity and clay mineralogy. Interfaces carry Gaussian roughness with amplitude $1$--$4$~mm, and 20--70 gravel inclusions add clutter to the subgrade.

\paragraph{Targets.} Seven classes are modelled: three-phase ducts (\texttt{upvc\_triphase}, 31.14\% of targets), box culverts (\texttt{box\_culvert}, 27.41\%), water pipes (\texttt{upvc\_water}, 15.68\%), dry telecom ducts (\texttt{upvc\_air}, 8.67\%), metallic pipes (\texttt{pec}, 8.27\%), cable bundles (\texttt{cable\_bundle}, 8.05\%) and voids (\texttt{sinkhole\_void}, 0.77\%). Centre depths lie in $[0.25,1.40]$~m ($[0.50,1.40]$~m at 400~MHz) and radii in $[1.5,30]$~cm; culverts are $0.4$--$0.8$~m wide and $0.4$--$0.6$~m high (with $0.08$~m concrete walls). The scene-level fill level for conduits and culverts follows a zero-and-one-inflated Beta (ZOIB) mixture: a quarter of scenes are dry, a quarter are full, and the rest are partially filled (fill drawn from $\mathrm{Beta}(2,2)$). Targets keep at least 5~cm clearance from each other, the pavement surface and the domain boundaries.

\subsection{Wavefield Simulation and Numerical Validation}\label{sec:dataset_sim}
\begin{figure}[t]
  \centering
  \includegraphics[width=0.86\textwidth]{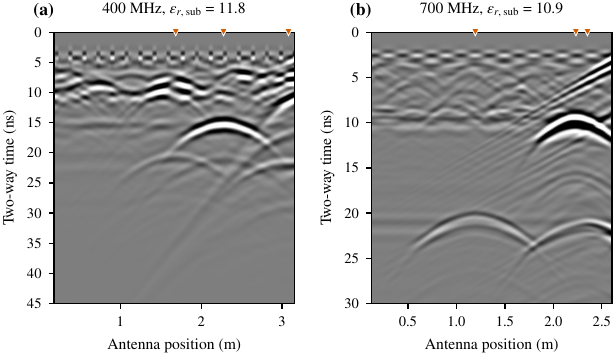}
  \Description{Two grey-scale radargram images, one at 400 MHz and one at 700 MHz, with antenna position on the horizontal axis and two-way travel time on the vertical axis; a bright horizontal band near the top is the surface reflection, curved arcs below it are reflections from buried targets, and triangles above each plot mark the target positions.}
  \caption{Example $640\times640$ images (Tier~3) of two test scenarios, each with three targets: (a) 400~MHz, 45~ns window, 120 traces; (b) 700~MHz, 30~ns window, 125 traces. Triangles on the top axis mark the lateral position of each target. The horizontal band near the top is the direct wave and the reflection from the pavement surface (the source wavelet peaks at $\sqrt{2}/f_0$, 3.5~ns at 400~MHz and 2.0~ns at 700~MHz); the arcs below it are reflections of the targets.}
  \label{fig:dual_frequency}
\end{figure}

Wavefields are computed by solving the 2D transverse-magnetic (TM) Maxwell equations in lossy media using a Yee-cell finite-difference time-domain (FDTD) scheme~\cite{yee1966numerical} implemented in PyTorch on GPUs, terminated with convolutional perfectly matched layer (CPML) boundaries. The grid is frequency-dependent: $\Delta x=\Delta z=3.5$~mm and $\Delta t=8.254$~ps at 400~MHz, and $2.5$~mm and $5.896$~ps at 700~MHz, yielding a Courant--Friedrichs--Lewy (CFL) number $c\Delta t/\Delta x\approx0.707$, reaching the 2D stability limit $1/\sqrt{2}$. In the wettest subgrade ($\varepsilon_{r,\mathrm{sub}}=24.5$), this provides about 17 cells per shortest significant wavelength at 400~MHz ($f_{\max}\approx1$~GHz). At~700~MHz ($f_{\max}\approx1.75$~GHz), the grid resolves 14 cells per wavelength, well above the standard numerical minimum of 10~\cite{taflove2005computational}. The excitation is a Ricker wavelet. At 400~MHz each B-scan synthesises 120 traces at 2.5~cm spacing over a 45~ns window; at 700~MHz, 125 traces at 2.0~cm spacing over 30~ns. Both trace spacings remain strictly below the spatial Nyquist threshold ($\lambda_0/4$, equal to $3.8$ and $2.2$~cm in the wettest subgrade), preventing spatial aliasing of the hyperbola limbs (Fig.~\ref{fig:dual_frequency}).

\paragraph{Solver Validation.} The custom GPU solver was validated against gprMax~4.0.1~\cite{warren2016gprmax}. On two canonical cases (homogeneous soil, metallic cylinder; $R=8$~cm at $0.50$~m, 400~MHz, and $R=5$~cm at $0.35$~m, 700~MHz) the A-scans agree with Pearson $r=0.9996$ and $0.9994$. On 20 pavement scenarios (10 per frequency, depths $0.35$--$1.50$~m) the mean Pearson $r$ is $0.973$, SSIM $0.995$ and NRMSE $3.52\%$; agreement is lower at 400~MHz (NRMSE $5.53\%$, above our $5\%$ tolerance) than at 700~MHz ($1.51\%$), plausibly owing to the coarser spatial discretisation at 400~MHz ($3.5$~mm versus $2.5$~mm). Waveforms were normalised individually; the uncalibrated raw amplitude discrepancy ranges from $23.4\%$ to $30.5\%$ due to differing source current injection models, confirming that numerical agreement holds in waveform morphology rather than calibrated amplitude.

\subsection{Sampling, Labelling and Scenario Splits}\label{sec:dataset_sampling}\label{sec:splits}
\paragraph{Sampling Design and Geometric Audit.} The 11 continuous and discrete environmental parameters (three per pavement layer, $\varepsilon_{r,\mathrm{sub}}$, $\sigma_{\mathrm{sub}}$, interface roughness amplitude, gravel count and fill level) are sampled via an 11-dimensional Latin hypercube design~\cite{mckay1979lhs}; the largest pairwise correlation in magnitude among the 11 parameters is $0.027$ (base thickness with base permittivity) across the 10,000 scenarios, confirming quasi-orthogonality across the parameter space. Kolmogorov--Smirnov tests against the design bounds yield $D\le0.0009$ for every continuous parameter; the integer gravel count passes a discrete $\chi^2$ goodness-of-fit test ($p>0.9999$). Scenes contain one utility (30\%), two (45\%), three (20\%) or a challenging edge-case layout (5\%). An exhaustive geometric audit confirmed zero overlapping targets across all 10,000 scenes.

\paragraph{Target Annotations.} For each target, the Tier-3 label provides the class, bounding box, exact depths ($z_c, z_{\mathrm{top}}$) and dimensions. Bounding boxes are derived analytically from scene geometry alone, ensuring non-circularity with respect to radargram pixels. Arrival times are calculated across the layered permittivity profile, with pulse peaks placed $0.37$ of the source period ($0.37/f_0$) after crown arrivals. Vertical box spans match the source wavelet $-20$~dB duration around this peak, lateral spans cover the finite-aperture hyperbola, and all boxes are clipped to image boundaries. Shadow delays from overlying targets are omitted, affecting only 477 of the 17,758 boxed targets ($2.7\%$), preserving strict geometry-based annotation independence across all scenarios without introducing ad-hoc multi-target coupling heuristics.

\begin{figure}[t]
  \centering
  \includegraphics[width=0.62\textwidth]{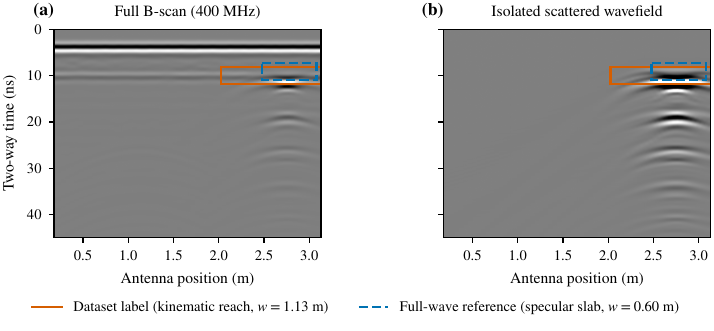}
  \Description{Two side-by-side radargram panels showing a box culvert reflection at 400 MHz: (a) full B-scan showing the dataset label box and the FDTD reference box; (b) isolated scattered wavefield obtained by subtracting the empty background scene, showing the primary specular reflection of the flat slab and the lower-amplitude edge diffractions and ringing reverberations.}
  \caption{Box culvert reflection and bounding box at 400~MHz: (a) full B-scan; (b) isolated FDTD scattered wavefield. The dataset label (solid vermillion) encloses the primary pulse and lateral kinematic reach ($w=1.13$~m). The full-wave reference (dashed blue, $-20$~dB duration) captures the dominant specular reflection of the top slab ($w=0.60$~m), as corner diffractions fall below $-20$~dB.}
  \label{fig:culvert_reflection}
\end{figure}

\paragraph{Full-Wave Verification.} To establish an independent physical reference, for each of 152 targets across 80 validation scenes we simulated background subtraction without that target, isolating its scattered wavefield. Nine targets produce echoes outside the recorded window and lack released boxes. For the remaining 143 targets, evaluating primary reflection pulses within the $-20$~dB wavelet support yields an overall median IoU of $0.76$ between geometric labels and full-wave references ($0.74$ at 400~MHz, $0.79$ at 700~MHz), with a mean arrival-time error of $0.51$~ns. On cylindrical targets (100 pipes and cables), median IoU reaches $0.82$ (IQR $[0.75, 0.85]$). Box culverts (43 targets) exhibit a lower median IoU of $0.37$: as shown in Fig.~\ref{fig:culvert_reflection}, the geometric label adds an empirical kinematic reach ($w=1.13$~m) for excavation safety margins, whereas the FDTD $-20$~dB energy footprint is confined to the flat top slab ($w=0.60$~m) because corner diffractions fall below $-20$~dB relative to specular reflection.

\paragraph{Visibility Horizon.} Due to dielectric attenuation in lossy soil, certain deep targets produce no detectable echoes within the survey window (Sect.~\ref{sec:limits}). We provide a per-target \texttt{visible} flag, asserted when the reflection apex falls within the recording window and survey line. Of 19,000 targets, 17,758 are visible; the 1,242 invisible targets reside overwhelmingly at 700~MHz (12.1\% of its targets, versus 0.9\% at 400~MHz). The 700~MHz visible share drops with soil moisture, from 96.2\% in dry soil ($\varepsilon_{r,\mathrm{sub}}$ lower tercile) to 87.8\% and 79.2\% in medium and wet conditions (versus $>98.8\%$ at 400~MHz). The test split contains 230 invisible targets among 3,815; detection benchmarks strictly evaluate on visible (boxed) targets.

\paragraph{Scenario Splits and Leakage Prevention.} Scenarios are divided 70/10/20 into 7,000 training, 1,000 validation and 2,000 test B-scans (3,500/500/1,000 per frequency), stratified by depth tier and class. To preclude geometric data leakage, splits are grouped by exact target geometry ($1\,\mu$m tolerance), ensuring no layout appears in multiple splits. The test set comprises 3,815 targets (3,585 with a box), including 29 voids (27 boxed); split manifests are released in~\cite{anon_benchmark_repo}.

\section{In-Distribution Benchmark}\label{sec:benchmark}\label{sec:protocol}\label{sec:results}

\subsection{Subsurface Utility Detection (T1)}\label{sec:detection}

\paragraph{Tasks and Protocol.} The detection task (T1) evaluates spatial localisation and 7-class categorisation for every visible target within a Tier-3 radargram. We report standard COCO-style metrics ($\mathrm{mAP}_{50}$ and $\mathrm{mAP}_{50\text{--}95}$), operational precision and recall from the official Ultralytics validator, and per-class $\mathrm{AP}_{50}$. Because standard YOLO evaluation allows a single candidate box to receive multiple category assignments---a behaviour unsuitable for real-world automated utility mapping---we also report $\mathrm{AP}_{50}^{1}$, computed via an independent evaluation script enforcing strict one-label-per-box greedy matching at $\mathrm{IoU}=0.5$. For the end-to-end NMS-free RT-DETR-l, $\mathrm{AP}_{50}^{1}$ precisely reproduces the validator output ($0.8930$ versus $0.8931$). Statistical uncertainty is quantified via 95\% percentile bootstrap confidence intervals computed across 1,000 resamples of test images. Evaluations are restricted strictly to visible targets (3,585 boxed targets on the test split); invisible targets ($1,242$ across all scenarios) carry no bounding box and are excluded from T1.

Two detector architectures initialised from COCO pre-trained weights are trained: YOLO11-m~\cite{ultralytics2024yolo11} (one-stage CNN, 60 epochs, batch size 32) and RT-DETR-l~\cite{zhao2024rtdetr} (hybrid transformer, 40 epochs, batch size 16). Both process $640\times640$ single-channel inputs with horizontal flip augmentations only; vertical flips and mosaic mixing are strictly disabled to preserve the causal physical direction of the two-way travel time axis. Models are trained with random seed 0, and the checkpoint achieving peak validation metric is retained for one-shot test evaluation. Full classical detection pipelines (background filtering, migration, hyperbola fitting) are not benchmarked here; scene metadata (exact target depth, dielectric permittivity, and radii) facilitate their prospective development.

\begin{table}[t]
\centering
\caption{Detection benchmark on the \datasetname{} test set (2,000 B-scans, 3,585 targets with a box). The first four metrics come from the Ultralytics validator. $\mathrm{AP}_{50}^{1}$ is our one-label-per-box evaluation with its 95\% bootstrap interval. Parameters are for the trained 7-class model.}
\label{tab:main}
\scriptsize
\setlength{\tabcolsep}{3.5pt}
\begin{tabular}{llcccccc}
\toprule
Method & Type & Params & $\mathrm{mAP}_{50}$ & $\mathrm{mAP}_{50\text{--}95}$ & Prec. & Rec. & $\mathrm{AP}_{50}^{1}$ [95\% CI] \\
\midrule
YOLO11-m & One-stage & 20.1M & 0.864 & 0.733 & 0.903 & 0.786 & 0.831 [0.802, 0.866] \\
RT-DETR-l & Transformer & 32.8M & \textbf{0.893} & \textbf{0.845} & \textbf{0.922} & \textbf{0.837} & \textbf{0.893} [0.867, 0.918] \\
\bottomrule
\end{tabular}
\end{table}

\paragraph{Overall Comparison.} Table~\ref{tab:main} summarises the benchmark. RT-DETR-l achieves superior performance across all detection metrics: $\mathrm{mAP}_{50}$ of $0.893$ versus $0.864$, and notably $\mathrm{mAP}_{50\text{--}95}$ of $0.845$ versus $0.733$, indicating substantially tighter bounding-box localisation. Under the one-label-per-box criterion, the $\mathrm{AP}_{50}^{1}$ gap remains significant ($0.893$ [0.867, 0.918] versus $0.831$ [0.802, 0.866]), with non-overlapping 95\% bootstrap confidence intervals. Because the YOLO11-m validation trajectory exhibited early oscillatory instability (best checkpoint at epoch 23 of 60), this comparison serves as an empirical baseline rather than a definitive ranking of architectural paradigms.

\paragraph{Per-Class Behaviour.} Per-class $\mathrm{AP}_{50}^{1}$ of RT-DETR-l (YOLO11-m; test boxes) reaches $0.981$ ($0.987$) for box culverts [1,014], the geometrically largest targets, $0.915$--$0.945$ ($0.884$--$0.921$) for the three uPVC utility classes, $0.927$ ($0.830$) for metallic pipes (\texttt{pec}), $0.856$ ($0.777$) for compact \texttt{cable\_bundle} [281], and $0.705$ ($0.513$) for \texttt{sinkhole\_void} [27]. Small cable bundles represent the most challenging frequent target class, while YOLO11-m exhibits noticeable degradation on metallic conduits. Given the wide bootstrap interval for \texttt{sinkhole\_void} ($[0.52, 0.85]$ due to $N=27$), findings for this safety-critical class remain provisional.

\begin{table}[t]
\centering
\caption{Stratified $\mathrm{AP}_{50}^{1}$ on the test set. Frequency subsets contain different scenarios with matched parameter distributions. Depth is the burial depth of each target; moisture bins are terciles of $\varepsilon_{r,\mathrm{sub}}$ per scene. Only targets with a box are counted. Intervals are 95\% bootstrap intervals over images.}
\label{tab:strata}
\scriptsize
\setlength{\tabcolsep}{4pt}
\begin{tabular}{llcccc}
\toprule
Factor & Subset & Targets & RT-DETR-l & 95\% CI & YOLO11-m \\
\midrule
\multirow{2}{*}{Frequency} & 400~MHz & 1,897 & 0.900 & [.861, .931] & 0.828 \\
 & 700~MHz & 1,688 & 0.896 & [.859, .932] & 0.848 \\
\midrule
\multirow{3}{*}{Depth} & $z\le0.6$~m & 712 & 0.856 & [.802, .909] & 0.789 \\
 & $0.6<z\le1.0$~m & 1,541 & 0.897 & [.856, .934] & 0.866 \\
 & $z>1.0$~m & 1,332 & 0.738 & [.694, .791] & 0.677 \\
\midrule
\multirow{3}{*}{Moisture} & $\varepsilon_{r,\mathrm{sub}}<14.8$ (dry) & 1,287 & 0.884 & [.848, .914] & 0.828 \\
 & $14.8\le\varepsilon_{r,\mathrm{sub}}<19.7$ & 1,145 & 0.902 & [.834, .954] & 0.848 \\
 & $\varepsilon_{r,\mathrm{sub}}\ge19.7$ (wet) & 1,153 & 0.905 & [.860, .948] & 0.825 \\
\bottomrule
\end{tabular}
\end{table}

\paragraph{Frequency, Depth and Moisture.} The two independent frequency subsets exhibit comparable detection performance for RT-DETR-l ($0.900$ versus $0.896$) and differ by only $0.02$ for YOLO11-m, well within statistical margins (Table~\ref{tab:strata}). Burial depth emerges as the dominant governing factor: targets deeper than $1.0$~m experience geometric spreading and propagation attenuation, scoring $\mathrm{AP}_{50}^{1} = 0.738$ [0.694, 0.791] compared to $0.897$ [0.856, 0.934] at intermediate depths ($0.6<z\le1.0$~m). The shallowest stratum ($z\le0.6$~m) exhibits a nominally lower score ($0.856$) due to interference with ground bounce and surface-wave ringing, though its bootstrap interval overlaps the intermediate tier. Conditioned on visibility within the recorded time window, soil moisture exerts negligible direct degradation on detection accuracy ($\mathrm{AP}_{50}^{1} \approx 0.884$--$0.905$ across moisture terciles); moisture predominantly governs detectability by dictating the physical visibility horizon (Sect.~\ref{sec:splits}).

\begin{figure}[!htb]
  \centering
  \includegraphics[width=0.56\linewidth]{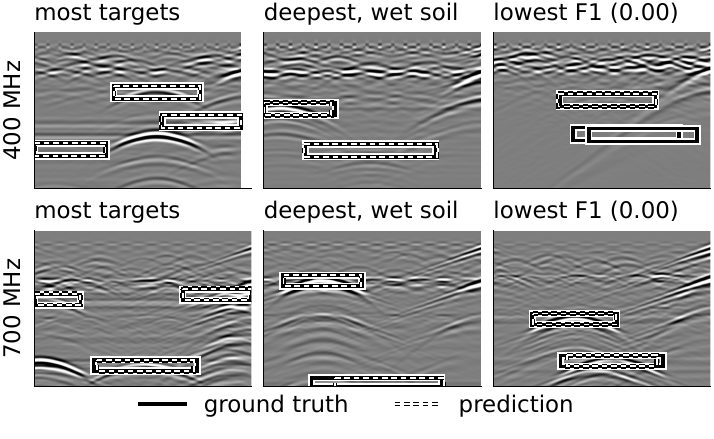}
  \Description{Six radargram panels, three at 400 MHz and three at 700 MHz, with ground-truth boxes drawn as solid black rectangles and detector predictions as white dashed rectangles with a black outline; the right-hand panels show a case with wrong or missing predictions.}
  \caption{RT-DETR-l on test B-scans (predictions with confidence $\ge0.25$; solid black: ground truth, white dashed: prediction). Scans per frequency follow a rule fixed beforehand: most boxes (left), deepest target in the wettest tercile (middle), lowest F1 with $\ge2$ targets (right). F1 requires a matching class: in both right panels every predicted box has the wrong class or is missing.}
  \label{fig:qualitative}
\end{figure}

\paragraph{Failure Cases.} Fig.~\ref{fig:qualitative} illustrates both characteristic failure modes: fine-grained category confusion despite accurate spatial localisation, and complete misses of deep, weak echoes. At 400~MHz (top right, $\text{F1}=0.00$), the detector accurately localises the upper pipe at $0.84$~m ($\text{IoU}>0.9$) but mistakes an air-filled pipe for a triphase conduit, while missing two faint, deep cable bundles ($r\approx2$~cm at $1.25$~m), yielding zero true positives. At 700~MHz (bottom right), two objects are well localised but both misclassified as air-filled pipes (a triphase conduit and a void), reflecting ambiguous hyperbola apex signatures.

\subsection{Crown Depth Estimation (T2)}\label{sec:depth}
Task 2 (T2) evaluates the prediction of crown burial depth $z_{\mathrm{top}}$ (excavation soil cover) within strict engineering tolerances of $\pm5$, $\pm10$ and $\pm20$~cm, as well as the over-estimation rate. In municipal civil engineering, depth over-estimation represents the critical safety hazard: predicting utilities deeper than their physical crown creates severe risks of premature mechanical strike damage during heavy excavation. T2 is evaluated on ground-truth boxes to isolate pure depth regression error, and on detector predictions (confidence $\ge0.25$, matched to the true class at $\text{IoU}\ge0.5$, with the match rate reported). A bounding box provides a two-way travel time (its upper edge plus half the support duration of the source wavelet), and the \emph{baseline B0} converts arrival time to depth via a single linear calibration per frequency, $z=a\,t+b$, fitted exclusively on the training split and frozen. B0 incorporates no soil permittivity information, providing an operational benchmark.

On ground-truth boxes of the test split (3,585 targets), B0 achieves a mean absolute error (MAE) of $4.80$~cm [4.65, 4.96] (bootstrap over scenes), with a median of $3.73$~cm; $62.8\%$, $87.9\%$ and $99.7\%$ of targets satisfy tolerances of $\pm5$, $\pm10$ and $\pm20$~cm, while $4.5\%$ are predicted deeper than ground truth by more than $10$~cm. Prediction error correlates strongly with soil moisture (Table~\ref{tab:depth}): MAE is lowest in the intermediate moisture tercile ($2.44$~cm), where the single calibrated velocity matches true average propagation, but increases markedly in dry ($6.19$~cm) and wet soil ($5.59$~cm). In wet soils, $13.7\%$ of targets are overestimated by more than $10$~cm due to pronounced dielectric slowing (the effective velocity varies by a factor of approximately 1.5 across $\varepsilon_{r,\mathrm{sub}}$). The error also compounds with crown depth ($2.39$, $5.26$, and $7.99$~cm).

\begin{table}[!htb]
\centering
\caption{Depth on test targets with ground-truth boxes. MAE in cm; ``within'': share within $\pm10$~cm; ``over'': share predicted deeper than the truth by more than $10$~cm; M1: mean over three seeds. Depth bins use the crown depth $z_{\mathrm{top}}$, so counts differ from Table~\ref{tab:strata}.}
\label{tab:depth}
\scriptsize
\setlength{\tabcolsep}{3.5pt}
\begin{tabular}{llcccccc}
\toprule
 & & & \multicolumn{2}{c}{B0} & \multicolumn{3}{c}{M1 (ResNet-18)} \\
\cmidrule(lr){4-5}\cmidrule(lr){6-8}
Factor & Subset & Targets & MAE & over & MAE & within & over \\
\midrule
 & All & 3,585 & 4.80 & 4.5\% & \textbf{2.26} & 97.7\% & 0.8\% \\
\midrule
\multirow{3}{*}{Moisture} & dry & 1,287 & 6.19 & 0.0\% & \textbf{2.50} & 96.4\% & 0.0\% \\
 & middle & 1,145 & 2.44 & 0.2\% & \textbf{2.09} & 98.7\% & 0.6\% \\
 & wet & 1,153 & 5.59 & 13.7\% & \textbf{2.17} & 98.1\% & 1.9\% \\
\midrule
\multirow{3}{*}{Crown depth} & $\le0.6$~m & 1,287 & 2.39 & 0.0\% & \textbf{0.92} & 100\% & 0.0\% \\
 & $0.6$--$1.0$~m & 1,547 & 5.26 & 6.8\% & \textbf{2.37} & 98.9\% & 0.9\% \\
 & $>1.0$~m & 751 & 7.99 & 7.3\% & \textbf{4.34} & 91.5\% & 1.8\% \\
\bottomrule
\end{tabular}
\end{table}

\paragraph{Hyperbola Fitting (B2).} As classical velocity-analysis references, point-diffractor hyperbolas were fitted within each box using four objective scoring rules (amplitude envelope, semblance, Hough counts, and trace-wise robust picking), calibrated on 300 training scenes. All four classical approaches perform markedly worse than B0 on ground-truth boxes (MAE $8.8$--$17.8$~cm). The breakdown stems from velocity estimation: while apex arrival times are accurately recovered, refractive distortion across layered pavement strata corrupts hyperbolic curvature, causing fitted velocities to correlate poorly with true RMS velocity ($r = 0.46$--$0.60$).

\paragraph{Learned Regressor (M1).} M1 is a deep convolutional regressor based on ResNet-18 (ImageNet initialisation) that takes a $256\times256$ single-channel radargram crop centred on the box, normalised bounding-box coordinates, antenna frequency flag, and the B0 initial depth estimate, predicting an additive residual correction to B0 (L1 loss, 15 epochs, three random seeds, validation-selected checkpoint, evaluated once per seed on the test split) without access to scene metadata. M1 achieves an overall test MAE of $2.26\pm0.03$~cm; $97.7\%$ of targets fall within $\pm10$~cm, and the over-estimation rate drops to $0.8\%$, representing a statistically significant reduction of $-2.53$~cm [$-2.69$, $-2.39$] relative to B0. The improvement is most pronounced in high-moisture conditions, where MAE drops from $5.59$ to $2.17$~cm and over-estimation falls from $13.7\%$ to $1.9\%$. Deep targets ($>1$~m, MAE $4.34$~cm) and shadowed geometries under overlying utilities ($5.30$~cm) remain the primary sources of residual error.

Evaluated on detector-predicted bounding boxes from RT-DETR-l and YOLO11-m (matching $92.7\%$ and $91.0\%$ of visible targets, respectively), B0 yields an MAE of $4.56$ and $4.54$~cm, whereas M1 (three-seed mean) attains $1.98$ and $1.97$~cm. These figures characterise matched targets only and are conditioned on detector localisation.

\paragraph{Label Noise Floor.} On 143 of the 152 validation targets possessing full-wave FDTD references (Sect.~\ref{sec:dataset_sampling}; the remaining nine produce echoes outside the recording time window), converting reference arrival times to depth via exact layer permittivities yields an MAE of $2.08$~cm against physical $z_{\mathrm{top}}$. The $0.72$~ns arrival-time uncertainty in analytical geometric labels corresponds to approximately $2.1$~cm of spatial depth. Consequently, the $2.26$~cm MAE achieved by M1 effectively approaches the intrinsic physical noise floor of the annotations, demonstrating that the learned regressor extracts nearly all accessible depth information from the radargram.

\section{Generalisation and Transfer Analyses}\label{sec:generalisation}

\paragraph{Protocol.} Models employ YOLO11-m from COCO weights, trained as in Sect.~\ref{sec:protocol} (batch 32, horizontal flips, seed~0, in-domain validation checkpoint) and evaluated on the held-out test split (2,000 B-scans, 3,585 targets) via $\text{AP}_{50}^{1}$ with 95\% bootstrap intervals.

\subsection{Held-Out Conditions}
To evaluate out-of-distribution (OOD) robustness across parameter space, models are trained on restricted sub-domains and evaluated on excluded partitions (Table~\ref{tab:ood}), benchmarked against an in-distribution control trained on 3,500 uniform scenes.
\begin{table}[!tb]
\centering
\caption{Held-out-condition experiments: $\text{AP}_{50}^{1}$ on the test targets of the condition that was absent from training, with 95\% bootstrap intervals, against a control trained on 3,500 random scenes}
\label{tab:ood}
\scriptsize
\setlength{\tabcolsep}{3.5pt}
\begin{tabular}{llcc}
\toprule
Trained on & Tested on (targets) & Held-out model & Control \\
\midrule
400~MHz only (3,500 scenes) & 700~MHz (1,688) & 0.294 [.271, .330] & 0.736 [.703, .779] \\
700~MHz only (3,500) & 400~MHz (1,897) & 0.454 [.436, .488] & 0.766 [.718, .814] \\
$\varepsilon_{r,\mathrm{sub}}<19.7$ (4,724) & wet tercile (1,153) & 0.687 [.653, .750] & 0.742 [.704, .802] \\
shallow + medium tiers (3,543) & deep-tier scenes (1,869) & 0.617 [.571, .664] & 0.715 [.680, .757] \\
shallow + medium tiers (3,543) & $z>1.0$~m (1,332) & 0.395 [.358, .457] & 0.580 [.546, .634] \\
\bottomrule
\end{tabular}
\end{table}
Frequency constitutes the dominant distribution shift: single-frequency training induces severe cross-frequency loss of $0.31$--$0.44$ $\text{AP}_{50}^{1}$ in both directions ($0.708 \to 0.294$ on 700~MHz; $0.812 \to 0.454$ on 400~MHz). Hence, in-distribution frequency invariance (Table~\ref{tab:strata}) requires dual-frequency training. Conversely, soil moisture exhibits quasi-invariance: omitting the wettest tercile ($\varepsilon_{r,\mathrm{sub}} \ge 19.7$) incurs negligible loss on wet substrates ($0.687$ vs.\ $0.742$, overlapping CIs). Omitting the deepest tier degrades deep scenes by $0.098$ ($0.617$ vs.\ $0.715$), concentrated on targets deeper than $1.0$~m ($0.395$ vs.\ $0.580$).

\subsection{Training-Set Size and Perturbations}
Nested random training subsets reveal log-linear empirical scaling: $\text{AP}_{50}^{1}$ ascends steadily across 100 ($0.273$), 500 ($0.534$), 1,000 ($0.623$), and 3,500 ($0.746$) to 7,000 scenes ($0.831$). The trajectory exhibits no plateau, with deep targets ($z > 1.0$~m) gaining most ($0.122 \to 0.677$; small subsets received expanded epoch budgets).
Zero-retraining inference under input perturbations reveals differential sensitivity (YOLO11-m / RT-DETR-l): linear background subtraction and temporal time-zero shifts of $\pm8$ pixels ($0.05$--$0.07$~ns jitter) induce negligible variance ($|\Delta \text{AP}_{50}| \le 0.010$). Conversely, additive Gaussian noise degrades performance sharply ($\sigma=12$ grey levels: $-0.131$ / $-0.199$; $\sigma=25$: $-0.37$), demonstrating vulnerability to incoherent high-frequency noise.

\subsection{Transfer to Field Radargrams}
We benchmark on two public field sets. \textbf{Mojahid}~\cite{mojahid2025utilities} (Mendeley Data, DOI \href{https://doi.org/10.17632/ww7fd9t325.1}{\nolinkurl{10.17632/ww7fd9t325.1}}, CC BY 4.0) contains 131 original utility radargrams with ``Utility'' boxes (786 images after augmentation), 79 cavity and 75 intact scans; all augmented copies remain within the same split (39 test, 13 validation, 79 training originals). \textbf{Rebar}~\cite{elseicy2025rebar} (Zenodo, CC BY 4.0) comprises 2,528 labelled $320\times320$ radargrams of concrete reinforcement bars (single class; frequency unspecified). We filter to the 1,371 images carrying scan identifiers (34 scans) and split \emph{strictly by scan ID} across three seeds (489--674 test, 183--227 validation, 508--655 training pool images) to prevent spatial leakage. Rebar represents an independent structural domain shift from buried utilities. Field images are converted to greyscale and resized to $640\times640$.

\paragraph{Zero-Shot.} Simulation-trained detectors fail to transfer in a zero-shot regime. On Mojahid, image-level utility presence AUROC is $0.23$ (YOLO11-m) and $0.37$ (RT-DETR-l), well below chance, reaching $\approx 0.60$ only after standardizing input statistics. Centre-in-box localization AP is $0.148$ [0.116, 0.189] and $0.060$, comparable to uninformed random centroids ($0.081\pm0.005$ and $0.086\pm0.004$), and drops to zero at $\text{IoU}\ge0.3$. While our annotations enclose the primary reflection pulse whereas field annotations span the full hyperbola, this alone cannot account for the collapse. An identical zero-shot test on Rebar confirms this barrier: centre-in-box AP reaches only $0.08$--$0.12$ across both architectures, indistinguishable from random chance ($0.09$--$0.13$) with near-zero $\text{AP}_{30}$ ($<0.001$).

\paragraph{Fine-Tuning and Joint Training.} We fine-tune YOLO11-m (50 epochs, three seeds with scan-disjoint splits) on 10\%, 25\%, and 100\% of field training partitions from three initialisations: COCO weights, training from scratch (Rebar), and our simulation-trained detector. For Mojahid, we further evaluate a \emph{joint} variant: field images (relabelled as an eighth class to accommodate disparate box conventions) are co-trained alongside 2,000 simulated scenes, oversampling field scans to comprise $\approx 30\%$ of each mini-batch (noting that joint training incurs an expanded computational budget). Table~\ref{tab:fewshot} reports transfer results.

\begin{table}[!tb]
\centering
\caption{Field-data fine-tuning (test $\text{mAP}_{50}$, mean over three seeds, standard deviation of the best entry). ``Shuf.'': initialisation from a detector pre-trained on the same simulated images with labels permuted among images (control; epoch-25 checkpoint). Labels: Mojahid 8, 20, 79 original radargrams; Rebar 51--66, 127--164, 508--655 images.}
\label{tab:fewshot}
\scriptsize
\setlength{\tabcolsep}{2.6pt}
\begin{tabular}{lcccccccc}
\toprule
 & \multicolumn{4}{c}{Mojahid (utilities)} & \multicolumn{4}{c}{Rebar (independent)} \\
\cmidrule(lr){2-5}\cmidrule(lr){6-9}
Field labels & COCO & Shuf. & Sim.\ init. & Joint & COCO & Scratch & Shuf. & Sim.\ init. \\
\midrule
10\% & 0.035 & 0.024 & 0.133 & \textbf{0.328} $\pm$ .093 & 0.656 & 0.689 & 0.669 & \textbf{0.828} $\pm$ .010 \\
25\% & 0.199 & 0.265 & 0.394 & \textbf{0.492} $\pm$ .038 & 0.852 & 0.872 & 0.872 & \textbf{0.880} $\pm$ .035 \\
100\% & \textbf{0.697} $\pm$ .072 & 0.567 & 0.637 & 0.673 & 0.907 & 0.915 & 0.904 & \textbf{0.932} $\pm$ .014 \\
\bottomrule
\end{tabular}
\end{table}

On Mojahid, with 8 and 20 labelled originals, joint training decisively outperforms COCO initialisation by $+0.29$ $\text{mAP}_{50}$ across all three seeds at both 10\% and 25\% fractions, while outperforming plain simulation initialisation by $+0.20$ and $+0.10$. With 79 originals, this advantage narrows to a statistically indistinguishable $-0.024$, given COCO's substantial seed variance ($\pm0.072$) on this 39-scan test split. In contrast, on Rebar, simulation pre-training consistently and decisively outperforms COCO across every label fraction and 100\% of seeds: $+0.172$ at 10\%, $+0.028$ at 25\%, and $+0.025$ at 100\% labels.

A label-permutation control (``Shuf.'' in Table~\ref{tab:fewshot}) confirms that gains depend on physical image--label correspondence: at 10\% labels, the permuted checkpoint (epoch~25) yields no benefit over COCO ($0.024$ vs.\ $0.035$ on Mojahid; $0.669$ vs.\ $0.656$ on Rebar), whereas correct-label pre-training exceeds it by $+0.109$ and $+0.159$ (all seeds). Across both sets, both checkpoints (epoch~25 and terminal epoch~60), all label fractions, and all seeds, correct labels win in 32 of 36 paired comparisons. While Mojahid's small test split (39 originals) limits statistical power, the Rebar benchmark confirms that simulation pre-training robustly accelerates detector adaptation when field labels are scarce.

\section{Discussion and Conclusion}\label{sec:limits}\label{sec:conclusion}

\paragraph{Depth Horizon in Wet Soil.} Physical visibility is constrained by finite recording windows: in saturated subgrade ($\varepsilon_{r,\mathrm{sub}}\approx23$), after accounting for two-way travel time through asphalt and base plus source-wavelet delays ($9.5$~ns at 400~MHz, $7.8$~ns at 700~MHz, medians over wettest scenes), the 45~ns window at 400~MHz reaches target centres down to $\approx 1.45$~m, whereas the 30~ns window at 700~MHz reaches only $\approx 1.0$~m. Because target centres reach $1.40$~m, deep targets in wet soils produce echoes arriving after window closure and are unobservable (Sect.~\ref{sec:dataset_sampling}).

\paragraph{Limitations.} \datasetname{} relies on 2D synthetic modelling: utilities are assumed infinitely long and orthogonal to survey profiles, excited by an ideal line-source Ricker wavelet without explicit antenna feed and shielding dynamics~\cite{giannakis2019realistic}. Permittivities up to $24.5$ omit frequency-dependent dispersion and heavy plastic clays. Annotations isolate primary reflection pulses rather than full reverberant coda (median IoU of $0.76$ against full-wave references; $0.82$ on cylindrical targets). Models represent single training seeds; field transfer evaluations remain constrained by available public radargram collections (Mojahid: 131 radargrams; Rebar: 1,371 scan-labelled images).

\paragraph{Conclusion.} We introduced \datasetname{}, an open-access physics-validated dual-frequency benchmark for subsurface detection and depth estimation, comprising 10,000 urban pavement scenarios, 19,000 targets, verified physical annotations for 17,758 visible targets, and full-precision wavefields. Detection degrades primarily beyond $1.0$~m depth, while frequency constitutes the dominant distribution shift. Although direct zero-shot field transfer fails, simulation pre-training decisively accelerates detector adaptation under real-world label scarcity. A single-velocity kinematic baseline and a learned regressor (MAE $2.26$~cm, approaching the $2.08$~cm label noise floor) establish calibrated references for continuous depth estimation.

\paragraph{Data Availability.} Code and split manifests: \url{https://github.com/BonTapHoa/gpr-urban-vn-benchmark} (MIT / CC BY~4.0). Full multi-tier data are available to reviewers via private Harvard Dataverse preview (\url{https://dataverse.harvard.edu/previewurl.xhtml?token=c1a3328c-e06e-49b9-8351-52f6b7ce86ac}) and will be assigned a permanent public DOI upon acceptance.

\begin{credits}
\ifanonymous\else
  \subsubsection{\ackname} The authors thank the High School for the Gifted, Vietnam National University Ho Chi Minh City, for supporting the GPU computing resources used in this work, and acknowledge the GPU notebook time provided by Google Colab and Kaggle.
\fi
\subsubsection{\discintname} The authors have no competing interests to declare that are relevant to the content of this article.
\end{credits}

\bibliographystyle{splncs04}
\bibliography{references}

@article{peplinski1995dielectric,
  author    = {Peplinski, Neil R. and Ulaby, Fawwaz T. and Dobson, Myron C.},
  title     = {Dielectric properties of soils in the 0.3--1.3-{GHz} range},
  journal   = {IEEE Transactions on Geoscience and Remote Sensing},
  volume    = {33},
  number    = {3},
  pages     = {803--807},
  year      = {1995}
}

@article{yee1966numerical,
  author    = {Yee, Kane S.},
  title     = {Numerical solution of initial boundary value problems involving {Maxwell's} equations in isotropic media},
  journal   = {IEEE Transactions on Antennas and Propagation},
  volume    = {14},
  number    = {3},
  pages     = {302--307},
  year      = {1966}
}

@article{warren2016gprmax,
  author    = {Warren, Craig and Giannopoulos, Antonios and Giannakis, Iraklis},
  title     = {{gprMax}: Open source software to simulate electromagnetic wave propagation for {Ground Penetrating Radar}},
  journal   = {Computer Physics Communications},
  volume    = {209},
  pages     = {163--170},
  year      = {2016}
}

@article{jaw2013locational,
  author    = {Jaw, Siow-Wee and Hashim, Mazlan},
  title     = {Locational accuracy of underground utility mapping using ground penetrating radar},
  journal   = {Tunnelling and Underground Space Technology},
  volume    = {35},
  pages     = {20--29},
  year      = {2013}
}

@article{terhuurne2024gpr,
  author    = {ter Huurne, Ramon B. A. and Olde Scholtenhuis, Leon L. and Dor{\'e}e, Andr{\'e} G.},
  title     = {Ground penetrating radar at work: A realistic perspective on utility surveying in the {Netherlands} through a comprehensive ground-truth dataset},
  journal   = {Data in Brief},
  volume    = {54},
  pages     = {110329},
  year      = {2024},
  doi       = {10.1016/j.dib.2024.110329}
}

@article{mojahid2025utilities,
  author    = {Mojahid, Abdelaziz and El Ouai, Driss and El Amraoui, Khalid and El-Hami, Khalil and Aitbenamer, Hamou},
  title     = {Intelligent recognition of subsurface utilities and voids: A ground penetrating radar dataset for deep learning applications},
  journal   = {Data in Brief},
  volume    = {59},
  pages     = {111338},
  year      = {2025},
  doi       = {10.1016/j.dib.2025.111338}
}

@article{liu2025tigpr,
  author    = {Liu, Zhen and Cui, Bingyan and Gu, Xingyu},
  title     = {{TIGPR}: A multi-view ground penetrating radar detection data for damage assessment of transportation infrastructure},
  journal   = {Data in Brief},
  volume    = {60},
  pages     = {111665},
  year      = {2025},
  doi       = {10.1016/j.dib.2025.111665}
}

@misc{ultralytics2024yolo11,
  author    = {Jocher, Glenn and Qiu, Jing},
  title     = {{Ultralytics YOLO11}},
  howpublished = {\url{https://github.com/ultralytics/ultralytics}},
  year      = {2024}
}

@inproceedings{zhao2024rtdetr,
  author    = {Zhao, Yian and Lv, Wenyu and Xu, Shangliang and others},
  title     = {{DETRs} beat {YOLOs} on real-time object detection},
  booktitle = {Proceedings of the IEEE/CVF Conference on Computer Vision and Pattern Recognition (CVPR)},
  pages     = {16965--16974},
  year      = {2024}
}

@misc{anon_benchmark_repo,
  author       = {Tu, Dinh-Nguyen and Nguyen, Hoang-Thien-Nga and Dang, Hoai-Trung},
  title        = {{GPR-URBAN-VN: Code and Benchmark Repository}},
  howpublished = {\url{https://github.com/BonTapHoa/gpr-urban-vn-benchmark}},
  year         = {2026}
}

@article{giannakis2019realistic,
  author    = {Giannakis, Iraklis and Giannopoulos, Antonios and Warren, Craig},
  title     = {Realistic {FDTD} {GPR} Antenna Models Optimized Using a Novel Linear/Nonlinear Full-Waveform Inversion},
  journal   = {IEEE Transactions on Geoscience and Remote Sensing},
  volume    = {57},
  number    = {3},
  pages     = {1768--1778},
  year      = {2019}
}

@article{stifanic2025automated,
  author    = {{\v{S}}tifani{\'c}, Daniel and {\v{S}}tifani{\'c}, Jelena and An{\dj}eli{\'c}, Nikola and Car, Zlatan},
  title     = {An Automated System for Underground Pipeline Parameter Estimation from {GPR} Recordings},
  journal   = {Remote Sensing},
  volume    = {17},
  number    = {20},
  pages     = {3493},
  year      = {2025}
}

@book{taflove2005computational,
  author    = {Taflove, Allen and Hagness, Susan C.},
  title     = {Computational Electrodynamics: The Finite-Difference Time-Domain Method},
  edition   = {3rd},
  publisher = {Artech House},
  address   = {Norwood, MA, USA},
  year      = {2005}
}

@article{mckay1979lhs,
  author    = {McKay, Michael D. and Beckman, Richard J. and Conover, William J.},
  title     = {A comparison of three methods for selecting values of input variables in the analysis of output from a computer code},
  journal   = {Technometrics},
  volume    = {21},
  number    = {2},
  pages     = {239--245},
  year      = {1979}
}

@inproceedings{pham2018buried,
  author    = {Pham, Minh-Tan and Lef{\`e}vre, S{\'e}bastien},
  title     = {Buried object detection from {B}-scan ground penetrating radar data using {Faster-RCNN}},
  booktitle = {IEEE International Geoscience and Remote Sensing Symposium (IGARSS)},
  pages     = {6804--6807},
  year      = {2018}
}

@article{lei2019automatic,
  author    = {Lei, Wentai and Hou, Feifei and Xi, Jingchun and others},
  title     = {Automatic hyperbola detection and fitting in {GPR} {B}-scan image},
  journal   = {Automation in Construction},
  volume    = {106},
  pages     = {102839},
  year      = {2019}
}

@misc{elseicy2025rebar,
  author    = {Elseicy, Ahmed and Solla, Mercedes},
  title     = {Deep learning model for rebar detection from {GPR} data},
  year      = {2025},
  publisher = {Zenodo},
  doi       = {10.5281/zenodo.16902131},
  note      = {Dataset, CC BY 4.0}
}

@article{hu2025open,
  author  = {Hu, Da},
  title   = {Development of an Open {GPR} Dataset for Enhanced Bridge Deck Inspection},
  journal = {Remote Sensing},
  volume  = {17},
  number  = {13},
  pages   = {2210},
  year    = {2025},
  doi     = {10.3390/rs17132210}
}

@article{zhou2018automatic,
  author  = {Zhou, Xiren and Chen, Huanhuan and Li, Jinlong},
  title   = {An Automatic {GPR} B-Scan Image Interpreting Model},
  journal = {IEEE Transactions on Geoscience and Remote Sensing},
  volume  = {56},
  number  = {6},
  pages   = {3398--3412},
  year    = {2018}
}

@misc{zhou2022improving,
  author       = {Zhou, Xiren and Liu, Shikang and Chen, Ao and Fan, Yizhan and Chen, Huanhuan},
  title        = {Improving the Anomaly Detection in {GPR} Images by Fine-Tuning {CNNs} with Synthetic Data},
  howpublished = {arXiv preprint arXiv:2210.11833},
  year         = {2022}
}

@article{kang2026shape,
  author  = {Kang, Meiyan and Kaji, Shizuo and Lee, Sang-Yun and Kim, Taegon and Ryu, Hee-Hwan and Choi, Suyoung},
  title   = {Shape-Aware Topological Representation for Pipeline Hyperbola Detection in {GPR} Data},
  journal = {IEEE Sensors Journal},
  volume  = {26},
  number  = {3},
  pages   = {4313--4325},
  year    = {2026},
  doi     = {10.1109/JSEN.2025.3642308}
}

\end{document}